# Preserving decisions when shortening rating scales in language evaluation benchmarks

Bin Wen[1]* and Xinyu Li[2]

[1] Lijiang Culture and Tourism College, Lijiang, Yunnan, China

[2] Chengdu University of Information Technology, Chengdu, Sichuan, China

* Corresponding author    Bin Wen, wenbin@student.usm.my

**Acknowledgments**

The authors acknowledge support from the Intelligent Cultural Computing Innovation Platform of Lijiang Culture and Tourism College (project 2026sjpt01).

## Abstract

A benchmark can retain a separate annotation from every judge and still lose the distinctions that users need. We examine this problem when a five-point rating scale is shortened to four categories for release. Using fixed language model judgments, we compare all four adjacent merges and evaluate the selected mapping on held-out sources. Seven models rated 277 research ideas in the Research Idea Novelty Judgment Benchmark. Four models rated 800 SummEval summaries on four dimensions. Merging scores 3 and 4 maximized exact agreement in every training fold, raising agreement on held-out sources by 30.31 and 20.43 percentage points, respectively. For a user selecting ratings of at least 4, this merge concealed 91.44% and 62.29% of disagreements across the threshold. A decoder given only the released category reconstructed 21.87% and 29.27% of individual decisions incorrectly. Within SummEval, the share of conflicts concealed ranged from 40.43% for fluency to 93.30% for coherence. Protecting the threshold before choosing a merge preserved every decision while still increasing agreement in both resources. We provide a reproducible audit of all 16 contiguous partitions and a worked example of how to document which decisions a release supports.

## 1 Introduction

Four language models rated the coherence of the same news summary. One gave it a 4 and the other three gave it a 3. These are the ratings for item summeval_000_01 in the model judgments released by Raees (2026) for SummEval (Fabbri et al., 2021). Suppose a curator distributes a shorter scale that groups 3 and 4 together. A user would see four identical annotations. Even with a separate record for every judge, the user could no longer tell which one had rated the summary at least 4.

The loss depends on what the user wants to do. A second researcher looking for ratings of 5 could still answer that question for every annotation. Both researchers see the same agreement statistic. Only one can reproduce the original selection. The example concerns a possible redistribution of the scores. The source files preserve all five grades.

Language resources increasingly include evaluations produced by large language models (LLMs). A released judgment can support several analyses, from comparing summary quality to screening proposals for further review (Liu et al., 2023; Zheng et al., 2023; Schopf & Färber, 2026). A curator harmonizing scales across releases must decide which distinctions a common representation can afford to lose. Agreement is a tempting criterion because the curator can compute it directly from the available annotations. Yet a merge gains the most agreement precisely where judges often assigned neighboring grades.

We examine this choice in two resources. In the Research Idea Novelty Judgment Benchmark (RINoBench), a single score describes the novelty of a proposed idea. In SummEval, coherence, consistency, fluency and relevance describe different aspects of the same summary. This second setting lets us examine what a common release policy hides across dimensions, even when the items and judges stay the same.

Our first question is which disagreements disappear when developers choose a shorter scale by maximizing agreement. Our second is whether a user who receives only the released category can reconstruct an individual decision on an unseen source. Our third is how much agreement a curator gives up by protecting a specified decision before selecting a merge. We keep the category count fixed in the main comparison and vary the decision across all four cuts of the original scale.

We provide a method for answering these questions from existing scores, a worked release specification and code to reproduce the audit without access to the original models. Two supporting cases examine what happens when an unfamiliar verdict becomes an abstention or conflicting judgments become a tie. The cases show why a resource may need to record how a label was assigned as well as the label itself.

# 2 Related work

## 2.1 Agreement and the choice of categories

Cohen (1960) defined an agreement coefficient relative to the agreement implied by the two marginal label distributions. Feinstein and Cicchetti (1990) explained how concentrated margins can yield high observed agreement and a low coefficient. For linguistic annotation, Artstein and Poesio (2008) discuss how assumptions about the coding process shape the interpretation of reliability. James (2026) relates metric choice to annotation type, label imbalance and missing observations. These concerns apply directly when a model uses a small subset of an available scale.

For resource developers, the choice of labels affects both coverage and reliability. In web genre annotation, Asheghi et al. (2016) examined which pages fell outside an initial inventory and tested agreement for additional genres. We consider the reverse operation, in which an existing inventory is reduced after annotation. Warrens (2010) showed how combining categories can move Cohen’s kappa in either direction under the conditions studied there. Changing the coding scheme changes both agreement and its reference level. We use the unnormalized difference between them because its change can be expressed in the same percentage-point units as the change in observed agreement. We do not interpret that difference as a measure of semantic correctness.

Recent work on model judges makes the choice of estimand especially consequential. Rao and Callison-Burch (2026, preprint, arXiv 2606.00093) discuss redundancies among binary metrics and the consequences of handling abstentions in different ways. Our question is narrower. Given exactly the same judgments, which decisions can a new release still support? Chance correction alone does not specify which distinctions a user needs to retain.

## 2.2 Where a score enters the evaluation

LLM-based evaluation can combine a rubric, a generated explanation and a numerical or verbal verdict. G-Eval illustrates the use of structured evaluation steps for text generation (Liu et al., 2023). MT-Bench uses model-based judgments in dialogue evaluation and considers order effects (Zheng et al., 2023). These designs establish different kinds of comparisons. Two judges rating one summary, a single judge repeating a task, and a judge considering reversed answer orders have distinct sources of variation.

Format interventions can affect the generated answer itself. Ravikumar et al. (2026) studied output formats in information extraction. Molfese et al. (2025) evaluated different ways of extracting answers in multiple-choice tasks. Wang and Lee (2026) held outputs fixed to show that the measured effect of a prompt can depend on how answer boundaries are extracted. Fixed-output replay is thus an established design. Here the intervention acts on an already available ordinal score. This permits an exhaustive comparison of the representations obtainable by erasing adjacent boundaries.

### 2.3 What individual annotations preserve

A reason to distribute individual annotations is that disagreement can be informative. Read and Carroll (2012) used systematic disagreements in appraisal annotation to identify distinctions that might need clarification. In summarization, Verberne et al. (2018) examined variation among human selections and the use of multiple reference summaries. Frenda et al. (2025) survey resources that preserve individual labels to study different human perspectives.

We distinguish two operations that can obscure disagreement. Aggregation can replace several judgments with a single label. Recoding can leave every judgment in place while erasing distinctions within the label inventory. Our opening example involves the second operation alone. We make no assumption that differences between model judges represent human perspectives. The link is the information a resource must retain for users to inspect disagreement.

INoBench pairs research ideas with related work and uses a graded novelty rubric alongside written justifications (Schopf & Färber, 2026). Sternlicht et al. (2026, preprint, arXiv 2610.02022) demonstrate that novelty judgments can vary with prompt design. Our analysis conditions on the completed assessment, separating this source of instability from the consequences of a later mapping. We use the released model predictions rather than asking an additional model to infer a verdict from each explanation.

SummEval supplies a contrasting setting in which multiple properties of the same summary are rated separately (Fabbri et al., 2021). We analyze the model scores released by Raees (2026), retaining the identity of each dimension and source document. Resampling decisions matter when a collection contains several outputs for one source (Deutsch et al., 2021). We carry all the corresponding scores through a resample together. This also lets us ask whether one dimension drives a pooled result.

## 3 What survives a change of labels?

### 3.1 Comparing release formats for the same judgments

Let $X$ and $Y$ denote two scores for the same item on an ordered scale. For the main analysis each score lies between 1 and 5. A recorder applies the same deterministic map $f$ to both. We restrict attention to partitions into contiguous intervals. For example, the partition written 1 / 2 / 34 / 5 combines scores 3 and 4 and leaves the other grades separate. All comparisons retain the original item set. A rule that deletes failed cases requires separate accounting.

For one judge pair and one dimension, let $p$ and $q$ be the two vectors of marginal score frequencies, expressed as proportions. Observed agreement $A$ is the fraction of paired scores that are equal. The reference agreement $B$ is the expected proportion of matches under independent draws from the two empirical marginals, equivalently under a random permutation of one side in expectation. We report the difference $E$ in addition to $A$ and $B$.

$$A = \Pr(X = Y) \quad B = \sum_k p_k q_k \; E = A - B$$

We use empirical proportions throughout. $E$ is the numerator of Cohen’s kappa and remains defined when a recording scheme leaves a single category. It is sensitive to the marginals and has no universal quality threshold. Averaging over judge pairs takes place after calculating each pair’s reference agreement. Pooling scores across judges first would give another quantity.

If a single boundary between grades $j$ and $j + 1$ is removed, precisely the pairs occupying those two grades in opposite orders become agreements. Write $p_{ij}$ for the original joint proportion in cell $(i, j)$. The observed gain and its marginal contribution follow by adding the two cells and expanding the product of the merged margins.

$$\Delta A = p_{j,j+1} + p_{j+1,j}$$

$$\Delta B = p_j q_{j+1} + p_{j+1} q_j \; \Delta E = \Delta A - \Delta B$$

Thus a curator seeking the greatest exact agreement by removing one boundary will erase the adjacent distinction on which judges most frequently disagree. This identity provides a useful diagnostic. The empirical question is where that mass falls relative to a proposed use. The identity alone predicts neither its size nor the sign of the change in $E$.

## 3.2 Hidden disagreements and individual decision errors

Consider a binary decision $D$ that equals one when a score reaches a threshold $t$ and zero otherwise. A conflict occurs if the original scores lead to different decisions. Define $H$ as the share of these conflicts for which the recorded categories agree.

$$H = \Pr(f(X) = f(Y) \mid D(X) \neq D(Y))$$

The denominator contains only original conflicts. With none, $H$ is undefined. We also report the count of hidden conflicts and the original number of comparisons. For a single deletion, $H$ can be positive only when the deleted boundary is the decision boundary. For a wider merged interval, even non-adjacent scores can become indistinguishable. We pool the numerator and denominator across the specified pairs and dimensions, so strata with more conflicts contribute more to $H$.

A user of the released scores faces a second problem. Given only a recorded category $c$, can the original decision be recovered? Exact recovery on the declared scale is possible if and only if $D$ is constant on every set of scores assigned to the same $c$. To see necessity, consider two scores with the same stored category and opposite decisions. A decoder has only one output for that category and must fail for at least one score. For sufficiency, assign each category its common decision. With contiguous intervals this amounts to retaining the cut immediately below $t$.

Let $n(c,0)$ and $n(c,1)$ count individual judgments on the two sides of the decision within recorded category $c$. Among all deterministic decoders using $c$ alone, the smallest empirical error on $N$ judgments is

$$R^* = (1/N) \sum_c \min\{n(c,0), n(c,1)\}$$

Each category contributes its smaller count, since choosing the majority decision minimizes its errors independently. We distinguish this empirical optimum from error on held-out sources. The fraction of scores in a category spanning the threshold is an exposure measure. Many exposed observations may still be guessed correctly. Neither quantity requires an external truth label.

## 3.3 Choosing a representation for reuse

A curator with room for four grades can choose any of four adjacent merges. We compare two policies. The unrestricted policy maximizes agreement on the training sources. The constrained policy maximizes the same objective over the three merges that retain the specified decision boundary. Ties go to the lower boundary. If a downstream use is known before release, the latter policy has a simple guarantee of exact recovery. Its cost can be measured in the agreement that the curator forgoes.

We also examine a setting where the mapping has already been applied. A decoder knows which scores each category contains. It returns the common decision for an unambiguous category. For the mixed category it predicts the majority from the training sources only, resolving ties below the threshold. We compare pooling all judges and dimensions with estimating that majority separately for each judge and dimension. No decoder has access to the text, rationale or held-out original score.

# 4 Data and study design

## 4.1 Source resources and model annotations

Table 1 distinguishes individual ratings from pairwise comparisons. A grade from one judge enters several pairs. All analyses condition on the available judges. We distinguish agreement among models from agreement with human annotators and from repeatability of a single model.

**Table 1** Structure of the two graded panels

| Resource | Clusters | Items | Ratings | Pairs |
| --- | --- | --- | ---: | ---: |
| RINoBench | 277 ideas | 277 ideas | 1,939 | 5,817 |
| SummEval | 50 documents | 800 summaries | 12,800 | 19,200 |

Pairs are within-item judge comparisons. The 800 summaries provide 3,200 item–dimension combinations.

The RINoBench test release comprises 277 distinct source identifiers from the International Conference on Learning Representations (ICLR), with 106 from 2022 and 171 from 2023. Each item describes a research idea and related work. We used the five-level scores released for DeepSeek-R1, Llama-3.1-8B-Instruct, Llama-3.3-70B-Instruct, Llama-4-Scout-17B-16E-Instruct, GPT-5 (2025-08-07), GPT-OSS-120B and o3 (2025-04-16). These files contain completed predictions. They cannot establish how often an initial response required repair.

The prediction lists follow the test order in the generation code. We verified lengths, uniqueness of source identifiers and the range of all predictions. For each model, mean absolute error and macro-averaged F1 against the supplied reference reproduced the released values to within $10^{-10}$. These checks support the positional alignment without independently proving every match. Reference scores enter the alignment check only. Our main comparison uses all 21 unordered model pairs per idea.

The second panel consists of the cached SummEval judgments of Raees (2026). The underlying resource contains generated summaries of news articles (Fabbri et al., 2021). The released evaluation uses the first 50 source documents and 16 summaries per document. Llama-3.1-8B, Qwen2.5-7B, Gemma-2-9B and Claude Sonnet 4.6 each scored coherence, consistency, fluency and relevance. Every judge had a parsed score for all 800 summaries on each dimension. We formed six unordered judge pairs within each dimension and never paired different dimensions.

## 4.2 Decisions, partitions and held-out evaluation

The focal decision treats a score of at least 4 as reaching the target. On RINoBench the cut separates incremental or partial novelty from the two highest novelty categories. On SummEval it is a hypothetical high-rating filter. We do not attribute this filter to the resource creators. To examine dependence on the intended use, we repeat the decision analysis at thresholds 2, 3 and 5. Each threshold defines a different decision applied to the same grades.

We first compare the four single-boundary deletions. We then enumerate the 16 contiguous partitions obtained by retaining or deleting each of the four boundaries, including the original scale and a constant output as checks. The constant output has unit observed and expected agreement and zero excess. It is an extreme diagnostic, with no role as a candidate in policy selection.

For each RINoBench fold, we removed one idea with all seven scores. For each SummEval fold, we removed one source document with all its summaries, dimensions and judges. We selected one four-grade scheme on the remaining sources and decoded the omitted judgments using the procedure in Section 3.3. For SummEval, the rule is shared across dimensions to model a common export format. The more informed decoder can still use dimension and judge identity. We report errors over all held-out individual judgments. The training sets overlap, so folds are not independent replications.

## 4.3 Uncertainty and scope of inference

For observed agreement and the marginal reference we give each judge pair equal weight within a dimension, then average equally across dimensions. All strata within each panel have equal size. For conflict masking we divide the pooled count of hidden conflicts by the pooled count of conflicts. For individual recovery we weight judgments equally. These choices give distinct denominators even when the same underlying scores contribute to all three summaries.

We drew 10,000 paired bootstrap samples with replacement, using an idea as the cluster for RINoBench and a source document for SummEval. Each draw retained the entire panel for each selected cluster. We recalculated both marginal distributions and all contrasts within a draw. Intervals are the 2.5th and 97.5th percentiles of the resulting estimates. They describe source variability conditional on the judges. Neither the 5,817 research comparisons nor the 19,200 summary comparisons constitute independent samples.

These analyses are exploratory. We had seen the archival results and several RINoBench mappings before specifying the final comparisons. We examined the fixed-size comparison and the held-out policies after inspecting the broader mapping results. We do not treat the intervals as simultaneous or the external panels as preregistered tests. To examine dependence on panel composition, we repeated the descriptive counts omitting one judge at a time and separately by conference year or summary dimension.

## 4.4 Additional checks on recorded verdicts

We examined two distinct uses of categorical records. First, a historical research-idea pipeline preserved completed verdict strings and their assigned statuses. From a constructed archive of 252 ideas, the earlier study selected all 99 marked non-novel by a provisional reference. Each received two runs under each of two prompt bundles, giving 396 completed judgments. The stored model identifier was deepseek-v4.1-flash. Within an idea, both bundles used the same evidence packet. The program used the same conversion rule in the two run branches. We read those branches as paired runs within a bundle.

The recorder converted letters to uppercase and spaces to underscores. It accepted seven strings and replaced every other string with INSUFFICIENT_EVIDENCE. The legacy prompt requested a status without listing the vocabulary. The full bundle supplied definitions and strings, changed confidence and citation instructions and moved other instructions. The comparison cannot isolate the effect of enumeration. Structural repair could occur before capture. First attempts were not archived.

We used provisional labels solely to reconstruct membership. The earlier account attributed judgments to both authors and dispute review to a relative of the corresponding author. Stored metadata also credits software agents, and the retained version of one input differs from the one described in the adjudication log. No time-ordered human review log resolves this discrepancy. Accordingly, these records support no estimate of expert accuracy. As a descriptive contrast we separately tabulated the origin of final abstentions in 2,520 historical outputs across ten configurations of the 252 ideas.

Second, we examined 4,800 public MT-Bench comparisons across 80 questions, 30 model pairs and two turns (Zheng et al., 2023). The paired fields give the winner in model identity coordinates after reversing presentation order. We retained explicit errors as a separate audit category. We used the original turn in the comparison key and counted equal winners, explicit double ties and discordant outcomes. We then asked how often a published tie would be genuine if an analyst combined different outcomes into a tie. This is a counterfactual reporting convention.

## 4.5 Matched controls for invalid labels

A simulation separates a harmless change in spelling from a fallback that absorbs a genuine decision. A first latent judgment is an abstention with probability $a$. Otherwise it is low or high with probabilities 0.6 and 0.4. The second copies the first with probability $\rho$ and otherwise draws independently from the same distribution. On each side a non-abstention independently receives a distinct low or high alias with probability $d$. We encode literal types as distinct integers and apply four recording rules to identical pairs. One retains every spelling, one normalizes the two aliases, one sends both aliases to a new invalid code, and one sends them to the existing abstention code.

Only the last channel turns an alias paired with genuine abstention into agreement. The extra match probability over the invalid channel is therefore

$$G = 2(1 - \rho)a(1 - a)d$$

The factor two accounts for order. A copied latent judgment cannot form such a pair. We used three abstention probabilities (0.05, 0.20, 0.50), three copy probabilities (0, 0.6, 0.9) and five alias rates (0, 0.05, 0.25, 0.50, 0.90). For each setting we evaluated 5,000 replicates of 500 pairs. Each combination of $a$ and $\rho$ reused common latent draws and uniforms across alias rates. This checks the accounting under a known mechanism. It does not estimate an operational alias rate.

## 4.6 Computational workflow and writing assistance

The authors conducted the original experiments. ZCode assisted with English editing, and OpenAI Codex assisted with analysis code, numerical checks, and drafting and revising the English text. No new model ratings were requested for this secondary analysis. Figures were plotted from numerical results using Matplotlib 3.9.4.

# 5 Results

## 5.1 One erased boundary accounts for most of the gain

On the five-grade scale, RINoBench judges agreed on 3,732 of 5,817 comparisons (64.16%, 95% interval 61.39–66.99%). Their marginal reference was 60.43%. SummEval judges agreed on 8,455 of 19,200 comparisons (44.04%, 42.60–45.55%), against a reference of 32.07%. The panels differ considerably in their use of the scale. In the research panel, 1,457 of 1,939 scores were 4. In the summary panel, 5,128 of 12,800 were 4.

**Table 2** Agreement after a single adjacent merge

| Panel | Merge | A | B | E | $\Delta A$ | $\Delta E$ |
| --- | --- | ---: | ---: | ---: | ---: | ---: |
| RINoBench | Intact | 64.16 | 60.43 | 3.72 | 0.00 | 0.00 |
| RINoBench | 1 + 2 | 64.16 | 60.44 | 3.72 | 0.00 | 0.00 |
| RINoBench | 2 + 3 | 65.69 | 61.27 | 4.41 | 1.53 | 0.69 |
| RINoBench | 3 + 4 | 94.46 | 94.13 | 0.33 | 30.31 | −3.39 |
| RINoBench | 4 + 5 | 65.29 | 61.49 | 3.80 | 1.13 | 0.08 |
| SummEval | Intact | 44.04 | 32.07 | 11.97 | 0.00 | 0.00 |
| SummEval | 1 + 2 | 45.36 | 32.37 | 12.99 | 1.32 | 1.02 |
| SummEval | 2 + 3 | 53.05 | 40.01 | 13.04 | 9.02 | 1.07 |
| SummEval | 3 + 4 | 64.46 | 56.34 | 8.12 | 20.43 | −3.85 |
| SummEval | 4 + 5 | 56.02 | 45.29 | 10.73 | 11.98 | −1.24 |

A and B are percentages. E and changes from the intact scale are in percentage points. Model pairs and dimensions have equal weight. Rounding is applied after aggregation.

In both panels, the largest increase came from deleting the boundary between 3 and 4 (Table 2). The research panel gained 30.31 percentage points (27.90–32.68), while the independent-marginal reference rose by 33.70 points. The difference E consequently fell by 3.39 points (−4.34 to −2.43 for the signed change). The summary panel gained 20.43 points (19.35–21.52) against a reference increase of 24.28 points. Its E fell by 3.85 points (−4.66 to −3.06).

Figure 1 shows why the location of the merge matters even at fixed output size. Combining 2 and 3 increased E by 0.69 points in RINoBench and 1.07 points in SummEval. Combining 4 and 5 reduced E by 1.24 points in SummEval (−1.82 to −0.63), even though that mapping preserves every decision at the threshold of 4. A fall in E can therefore flag a change that leaves the specified action intact.

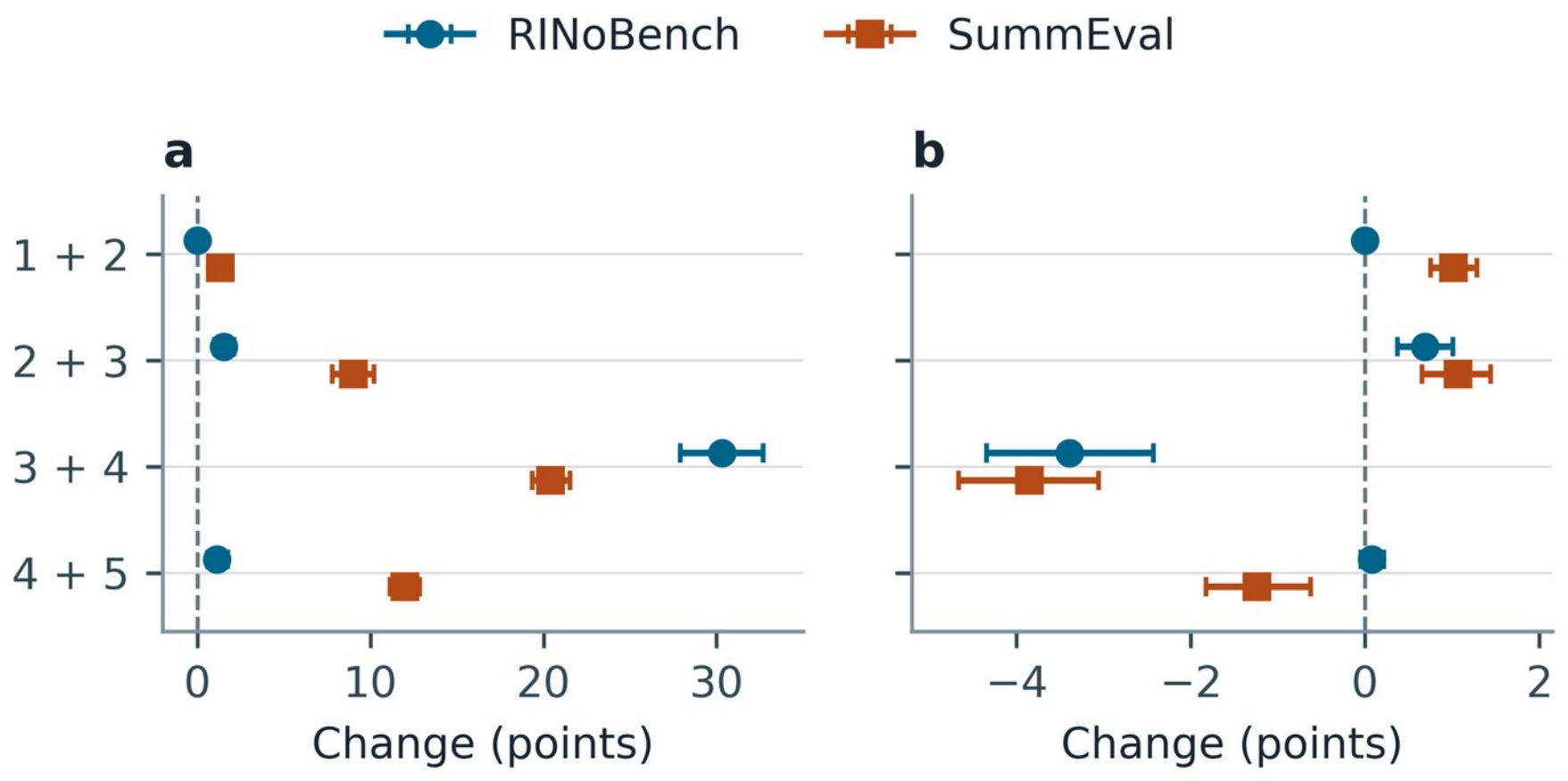

**Fig. 1** Changes after deleting one boundary at a time. Circles show RINoBench and squares show SummEval. Whiskers give 95% paired cluster bootstrap intervals. Panel a shows exact agreement and panel b subtracts the independent-marginal reference

## 5.2 What was lost at a threshold of 4?

The research panel had 1,928 comparisons in which the two judges were on opposite sides of the threshold. Of these, 1,763 were exactly a 3 paired with a 4. Erasing that boundary hid 91.44% of the conflicts (88.79–93.97%). In the summary panel 3,922 of 6,296 conflicts disappeared, or 62.29% (60.40–64.09%). The same counts are 30.31% and 20.43% of all comparisons. The larger conditional percentages answer a different question about the subset on which a decision was contested.

An individual score is a separate unit of analysis. For the research panel 1,881 scores fell into the mixed category, including 424 threes and 1,457 fours. The merged grade therefore left 97.01% of the scores ambiguous in principle. Always returning the majority decision within that grade would misclassify 424 of 1,939 scores (21.87%). In the summary panel the mixed grade contained 3,747 threes and 5,128 fours. Ambiguity affected 69.34% of all scores, with a minimum empirical error of 29.27% for a pooled decoder. More exposure to an ambiguous category need not imply a higher decoding error.

The full enumeration provided two useful checks. All eight partitions retaining the boundary permitted exact reconstruction. The other eight placed at least one grade from each side together. With the two-category release 123 / 45, agreement reached 66.86% in RINoBench and 67.21% in SummEval. Both values exceed the respective original agreements, yet the decision survives exactly. The complete tables for all thresholds and partitions are in Online Resource 2.

## 5.3 Choosing the merge on other sources

The agreement-maximizing policy selected the 3–4 merge in all 277 research folds and all 50 summary folds. With the threshold fixed at 4, it produced 424 and 3,747 individual recovery errors, respectively (Table 3). The held-out pooled decoder matched the in-sample minimum because the same side of the mixed category remained dominant in every training fold. Giving the decoder judge and dimension identity reduced the summary errors to 2,740 (21.41%). In the research panel the corresponding error count remained 424. The grades alone had discarded information that the identities could only partly replace.

**Table 3** Leave-one-source-out selection at a threshold of 4

| Panel | Policy | Merge | A (%) | Errors | Rate (%) |
| --- | --- | ---: | ---: | ---: | ---: |
| RINoBench | Unrestricted | 3 + 4 | 94.46 | 424 | 21.87 |
| RINoBench | Preserving | 2 + 3 | 65.69 | 0 | 0.00 |
| SummEval | Unrestricted | 3 + 4 | 64.46 | 3,747 | 29.27 |
| SummEval | Preserving | 4 + 5 | 56.02 | 0 | 0.00 |

Errors are individual scores decoded on the wrong side of the original cut using the stored category alone. Denominators are 1,939 and 12,800 judgments.

The constrained policy selected the 2–3 merge for every research fold and the 4–5 merge for every summary fold. Both retained exact decisions. Relative to unconstrained selection, the two exports gave up 28.78 and 8.45 percentage points of exact agreement. In each case the constrained release still agreed more often than the original five-grade resource.

Changing the downstream rule changed the interpretation completely. At thresholds 2, 3 and 5, both policies selected the 3–4 merge in every fold. All individual decisions were recoverable and no conflicting decisions were hidden. The stored grades and their agreement remained unchanged across these uses. Hence the large loss at 4 depends on the alignment of a particular decision with the modal adjacent disagreement.

### 5.4 What a shared scale hides across summary dimensions

A common four-category scale has different consequences across the four properties of a summary (Fig. 2). For coherence, 1,086 of the 1,164 pairs that disagreed about reaching 4 were split between 3 and 4. The opening example illustrates this frequent pattern. For fluency the same merge hid 1,001 of 2,476 conflicts. Fluency had more threshold conflicts than coherence, yet fewer of them disappeared. Both the conflict count and its hidden share matter when deciding what to document.

Consistency illustrates a different choice. Its most frequent adjacent disagreement was between 4 and 5. Merging those grades would remove 1,391 differences in score without hiding a single conflict at the cut of 4. The mapping preferred by agreement alone therefore depends on whether a curator specifies a shared format or considers each dimension separately. Online Resource 1, Table S4 gives the counts for all four dimensions.

The 3–4 merge gave the highest agreement in both research cohorts. It hid 691 of 716 conflicts in 2022 and 1,072 of 1,212 in 2023. Removing one judge at a time left the hidden share between 90.00% and 93.59% in RINoBench and between 55.56% and 72.53% in SummEval. Every reduced panel still favored the 3–4 merge when the choice was made on all remaining scores.

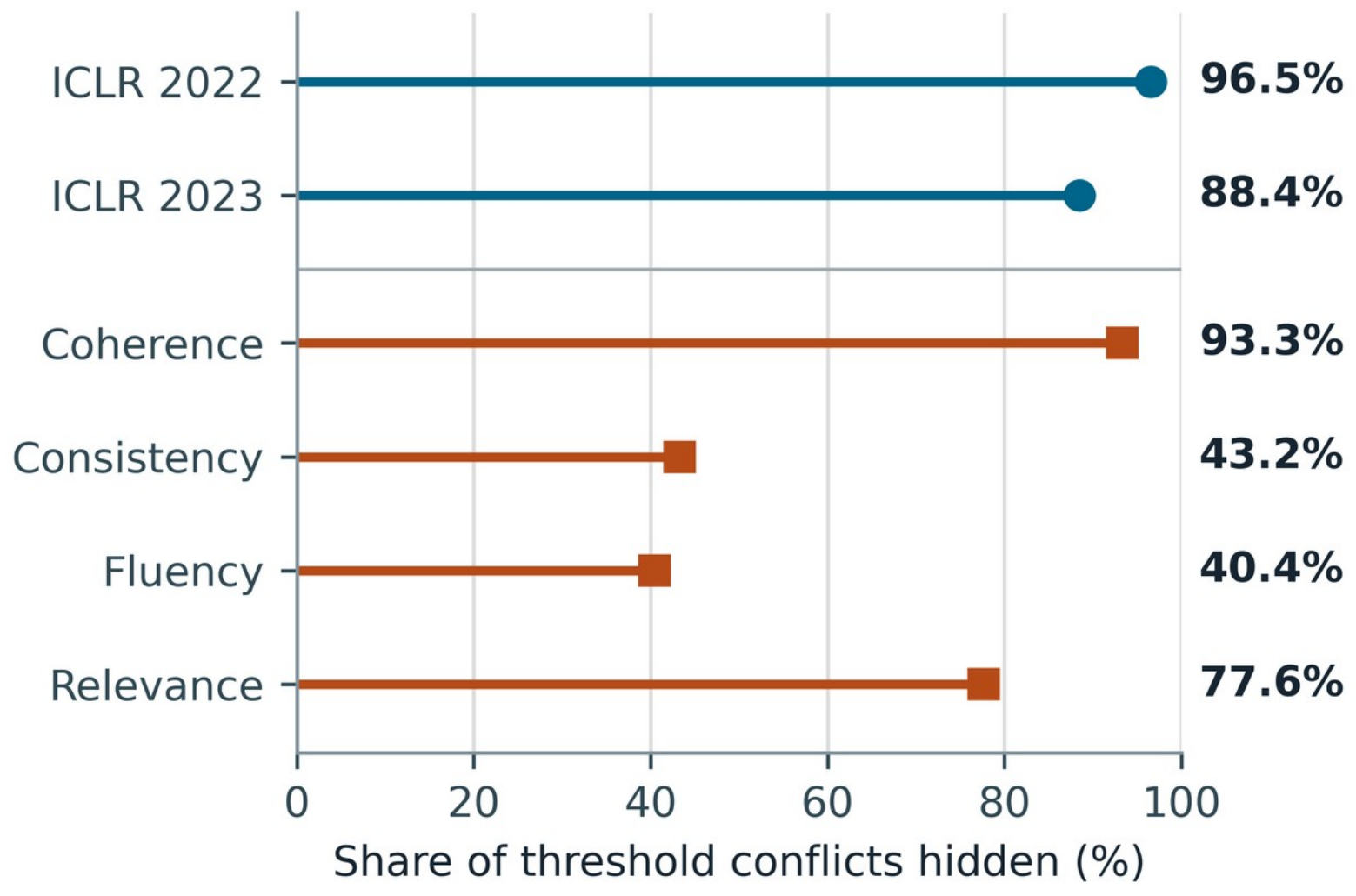

**Fig. 2** Share of decisions in conflict that the 3–4 merge hides at the threshold of 4. Circles separate research cohorts and squares separate summary dimensions. The denominator is the conflict count in each subset

### 5.5 Supporting case of a vocabulary fallback

The historical pipeline shows how a similar issue arises without deliberate scale compression. Under the legacy prompt, 194 of 198 completed strings fell outside the accepted vocabulary. Of the 195 recorded abstentions, one was an accepted abstention. The rejected strings included 148 occurrences of NOT_NOVEL, 17 of PRIOR_ART_FOUND, 22 of CANDIDATE_NOVEL and seven of NOVEL. No unrecognized string occurred among the 198 full-bundle judgments.

**Table 4** Repeated verdicts for the 99 selected research ideas

| Prompt | View | Matches | A (%) | B (%) | E (points) |
| --- | --- | ---: | ---: | ---: | ---: |
| Legacy | Literal | 69/99 | 69.70 | 57.88 | 11.82 |
| Legacy | Recorded | 96/99 | 96.97 | 97.01 | −0.04 |
| Full | Literal | 87/99 | 87.88 | 58.28 | 29.60 |
| Full | Recorded | 87/99 | 87.88 | 58.28 | 29.60 |

Both runs within each bundle used the same recorder. A match refers to equality of the two entries in the specified representation.

Of 30 literal disagreements under the legacy bundle, 27 disappeared in the final records. Seventeen involved two negative expressions and four involved two positive expressions. Five crossed from a positive to a negative expression and one involved a positive expression and an abstention. All five opposite-direction cases collapsed to recorded agreement. A direction code is a diagnostic reading of the string. It does not establish that a negative response identified a specific prior publication or that a positive response correctly certified novelty.

There is a particularly simple check on the 96 agreements in Table 4. In the two runs, 97 and 98 of 99 cases were recorded as abstentions. Their intersection must contain at least $97 + 98 - 99 = 96$ cases. The two runs attained this lower bound, with no additional matches. Even the least concordant pairing compatible with those marginal counts would have produced 96.97% agreement. The upper bound is 98 matches, since the smaller abstention count is 97 and at most one candidate claim can match.

The paired change in E was −11.86 points (95% interval −19.05 to −4.88, resampling 95 source-title clusters). The direction coding in Online Resource 1 offers a separate check. Both bundles produced 93 of 99 direction matches before fallback. The literal ordering of the bundles thus disappears with this diagnostic grouping, even before one considers the fallback. The evidence supports a dependence on representation rather than a ranking of prompt quality.

In the broader archive, only one of 2,520 completed strings was outside the vocabulary. Among 509 final abstentions, 487 retained a model abstention, one resulted from the vocabulary fallback and 21 carried a policy code. Of these 21, 18 had already expressed abstention and three had expressed another judgment. The completion rate was 100%, while 2,011 of 2,520 records (79.80%) were non-abstentions. This contrast precludes extrapolating the high rejection frequency in the legacy panel to well-specified pipelines.

## 5.6 Supporting case of order disagreement in dialogue evaluation

In MT-Bench, the two presentation orders agreed on a winner in 3,625 comparisons and explicitly agreed on a tie in 389. Among the other 786, 413 reversed the winner, 369 paired a tie with a winner and four involved an error. If an export turns all 786 into ties, the fraction labeled tie increases from 389/4,800 (8.10%) to 1,175/4,800 (24.48%). Only 33.11% of the resulting ties represent two explicit tie votes. Keeping the four errors separate gives 1,171/4,800 (24.40%). The three tie rates use the full comparison set as their denominator. The share of explicit ties uses only the 1,175 exported ties.

This example concerns order sensitivity. The two presentations are deliberately different. We count the recorded states that an export would combine, without treating reversed presentations as independent repeats. We make no claim that the public file itself erased the disagreements. It retains both fields and permits the distinction to be recovered.

## 5.7 A matched check on the role of abstention

When $a = 0.20$, $\rho = 0.60$ and $d = 0.25$, normalizing genuine aliases restored the original latent decisions in every simulated pair. The mean exact match was 74.88% after normalization, compared with 51.89% for the literal codes. Keeping one separate invalid code yielded 52.66%. Sending the same invalid codes to abstention yielded 55.87% and raised the recorded abstention rate from 20.00% to 40.01%.

The extra agreement due solely to sharing the abstention code was 3.21 points (Monte Carlo standard error 0.011 points), close to the analytic 3.20. The largest absolute deviation from the formula over 45 conditions was 0.034 points. Figure 3 shows the effect of varying the alias probability at fixed abstention prevalence. Every extra agreement relative to the separate invalid code joined different latent judgments. A separate error code still merges distinct aliases with each other, which is why preserving the original response offers greater diagnostic value.

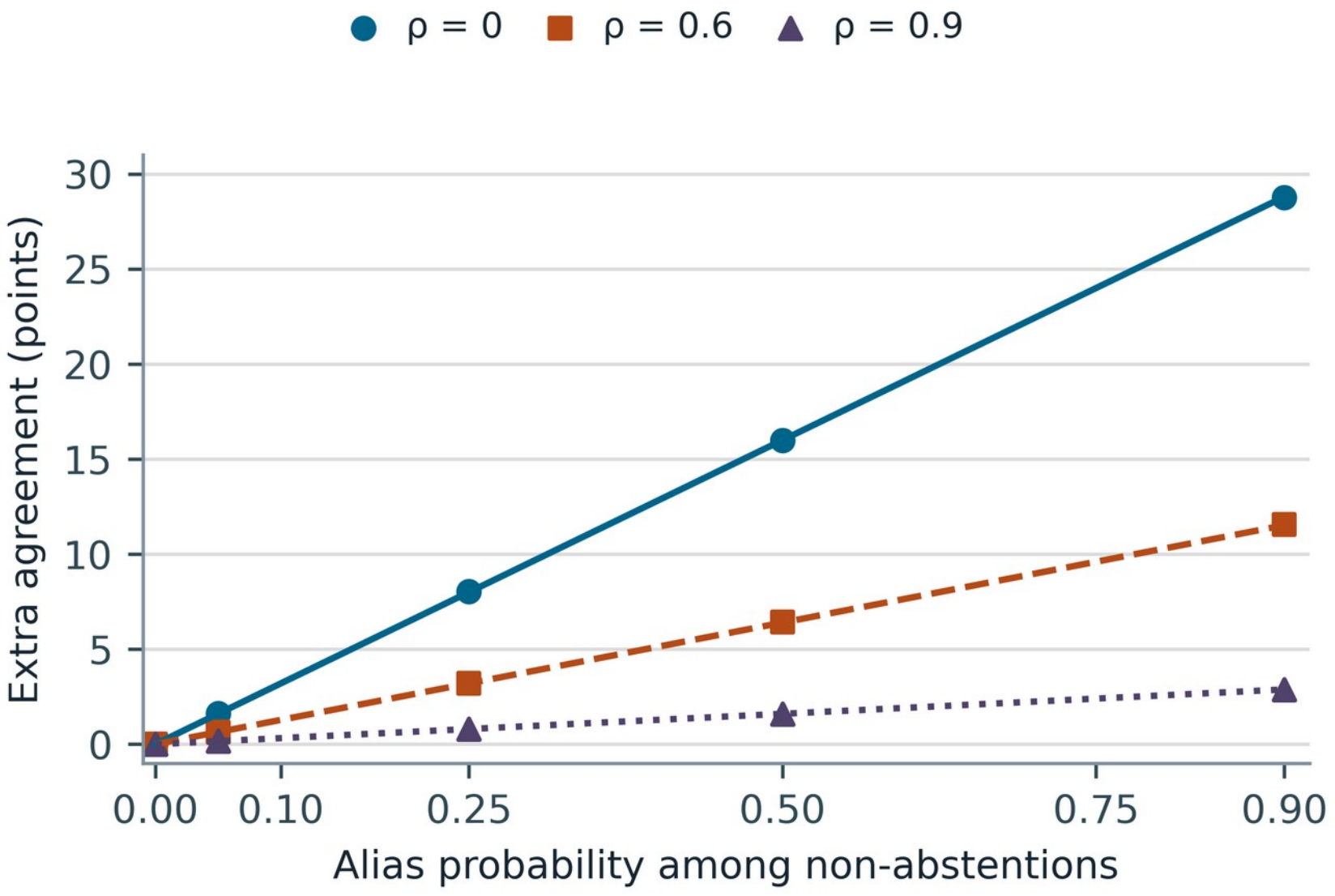

**Fig. 3** Extra exact agreement when aliases fall back to genuine abstention instead of a distinct invalid code. Lines give analytic values at 20% abstention and symbols show simulation means for each copy probability

# 6 Discussion

## 6.1 What does a higher agreement rate tell a resource user?

The two resources show why the location of disagreement matters. In the research panel, the largest gain comes from joining 3 and 4, a distinction that separates the two highest novelty categories from the rest. A reported agreement of 94.46% describes the released codes accurately. A user interpreting it as consensus about crossing that particular novelty threshold would miss 1,763 conflicting pairs. The original annotations support both calculations. A release containing only the merged codes supports just the first.

Adjustment for the marginal distributions addresses another question. In SummEval, merging 4 and 5 lowers excess agreement by 1.24 percentage points while preserving every decision at 4. A curator who rejected that mapping because of the decline would discard a useful option. Conversely, the same mapping is unsuitable for a user who must identify scores of 5. The intended use determines which boundary matters.

The disaggregated summary results also qualify the pooled estimate. A user interested in coherence would underestimate the hidden share by relying on the overall 62.29%. A user interested in fluency would overestimate it. A useful release therefore reports counts for the dimensions users will analyze separately, including the denominator of each conditional estimate.

## 6.2 A worked release decision for SummEval

Return to the four coherence ratings in the introduction. A curator required to supply four ordered categories and preserve the cut at 4 can release 1 / 2 / 3 / 45. The original 4 enters the top category, while the three scores of 3 stay one level below it. The user can recover the single qualifying annotation. This is the mapping selected under the constraint in all 50 held-out document folds. It yields 56.02% agreement, compared with 44.04% on the original scale. The unrestricted choice yields 64.46% but loses the distinction in the example.

The best option changes when the release must support several uses. If users also require a strict score of 5, then both the 3–4 and 4–5 boundaries must remain. A four-category format can still merge 1 with 2 or 2 with 3. If all four cuts must remain usable, every original grade must remain distinguishable. In that situation the natural release is the original five-grade scale with any shorter views supplied separately.

Online Resource 1, Section S7 gives a record-level example and the information needed to interpret it. A release should identify the source item, judge, dimension, original grade when available, mapping version and supported decisions. Keeping the judge and dimension helps some inferences, as the held-out decoding results show. Those identifiers alone cannot recover a distinction removed from a grade.

The same documentation principle extends to categorical verdicts. In the archival case, an abstention could mean that the evidence was insufficient or that the software did not recognize a string. In the order comparison, a tie could represent two tie votes or a conflict between winners. Each interpretation suggests a different follow-up. Preserving the original fields and the reason for conversion lets a user distinguish them.

## 6.3 Limits

The judges are a fixed, heterogeneous panel. The study covers machine learning research ideas and a subset of news summaries. It cannot estimate rates of recording loss in other disciplines, languages or model populations. The summary sample uses the first 50 documents of a released evaluation, and the large variation between dimensions limits interpretation of its pooled result. The two resources also differ in task, model composition and scoring instructions. The difference between their effect sizes cannot be assigned to any one factor.

We observe final grades, not complete generation traces for the public panels. The recodings are controlled scenarios. Their consequences do not imply that the original benchmark pipelines malfunctioned. The historical case documents a specific pipeline and a selected sample, while the MT-Bench analysis considers a possible export of preserved order judgments. We do not combine these sources into an estimated prevalence of software error.

Finally, retaining a decision does not make it correct. We deliberately avoided using uncertain historical reference labels as a scientific gold standard. Without an independently validated action or an observed downstream cost, the loss estimates quantify fidelity to a stated rule. Other users may value distance on the original scale, rankings, uncertainty or explanations. Those objectives require their own evaluation and may justify retaining more detail.

# 7 Conclusion

A language evaluation benchmark can retain one record per judge and still prevent users from reconstructing a decision. Across two resources, the four-category mapping with the highest agreement erased the same distinction in every held-out fold. The consequences varied sharply by threshold and by summary dimension. A curator who must shorten a scale can first protect the boundaries required by users, then compare agreement among the remaining mappings. Publishing the mapping and its decision limits alongside the scores makes that choice open to inspection.

# Supplementary information

Online Resource 1 (PDF)    Supplementary methods, all 16 partitions, sensitivity analyses, archival counts, dataset provenance and a worked example of a benchmark release.

Online Resource 2 (ZIP)    Derived data, analysis scripts, numerical results and figure sources for offline reproduction.

# Statements and Declarations

## Funding

The Intelligent Cultural Computing Innovation Platform of Lijiang Culture and Tourism College supported this work (project 2026sjpt01). The authors were responsible for study design, analysis, interpretation and manuscript preparation.

## Competing interests

Bin Wen is employed by the funding institution. The earlier account of the archival study identified both authors as reference contributors and a relative of the corresponding author as a dispute reviewer. Section 4.4 describes the limits of that attribution. The authors declare no other competing interests relevant to this work.

### Author contributions

Bin Wen contributed to conceptualization, methodology, software, formal analysis, investigation, data curation, visualization, writing and project administration. Xinyu Li contributed to investigation, data curation and validation of the underlying archive.

### Ethics and consent

This secondary analysis used archived computational judgments and public evaluation resources. No participants were recruited for this analysis and no individually identifiable participant data are reported. No ethics approval or waiver is documented for the historical archive. Consent for publication of identifiable personal data is not applicable.

### Data and code availability

Online Resource 2 contains the derived data and code needed to reproduce the results. See Online Resource 1 for dataset versions and access links. Input hashes identify the source files. The public sources are Schopf and Färber (2026), Raees (2026) and the MT-Bench archive (Zheng et al., 2023). The original internal evidence packets and unrestricted model rationales are not redistributed because permission to redistribute all underlying text has not been established.

# Preserving decisions when shortening rating scales in language evaluation benchmarks

Online Resource 1    Supplementary methods and results

Bin Wen[1]* and Xinyu Li[2]

[1] Lijiang Culture and Tourism College, Lijiang, Yunnan, China

[2] Chengdu University of Information Technology, Chengdu, Sichuan, China

* Corresponding author    Bin Wen, wenbin@student.usm.my

## S1 Reading the release tables

The two panels have the same grade alphabet but different tasks. A slash marks a retained boundary. For example, 12 / 34 / 5 denotes three output categories. For the cut at 4, the middle category mixes opposite decisions. The full enumeration includes the one-category control. The code reports missing conditional rates if their denominator is zero. No criterion for ranking model quality is inferred from the category frequencies.

In Tables S1 and S2, A denotes observed agreement, B the independent-marginal reference, E their signed difference and H the fraction of original conflicts hidden at 4. The last column is the percentage of individual ratings assigned to any category spanning the cut. All quantities are multiplied by 100. The table reports E in percentage points. A displayed zero can reflect rounding.

The resource files contain three different units. A single judgment is an individual score. A comparison uses two judges on the same item and dimension. A cluster is a whole research idea or news source. On SummEval a cluster contains 16 summaries, each with four scores per judge, giving 256 judgments and 384 comparisons. On RINoBench each cluster contains seven judgments and 21 comparisons. No comparisons across dimensions enter the estimate.

The paired bootstrap draws clusters uniformly with replacement. Numerical files give percentile intervals for each mapping. The confidence intervals do not license a family of simultaneous decisions across all mappings. In particular, neither agreement maximization nor the use of a near-constant scoring scheme is a significance test. All comparisons retain complete panels.

# S2 Contiguous partitions

**Table S1** RINoBench across all 16 partitions

| Partition | A | B | E | H | Ambiguous (%) |
| --- | ---: | ---: | ---: | ---: | ---: |
| 1 / 2 / 3 / 4 / 5 | 64.16 | 60.43 | 3.72 | 0.00 | 0.00 |
| 12 / 3 / 4 / 5 | 64.16 | 60.44 | 3.72 | 0.00 | 0.00 |
| 1 / 23 / 4 / 5 | 65.69 | 61.27 | 4.41 | 0.00 | 0.00 |
| 1 / 2 / 34 / 5 | 94.46 | 94.13 | 0.33 | 91.44 | 97.01 |
| 1 / 2 / 3 / 45 | 65.29 | 61.49 | 3.80 | 0.00 | 0.00 |
| 123 / 4 / 5 | 65.72 | 61.29 | 4.43 | 0.00 | 0.00 |
| 12 / 34 / 5 | 94.46 | 94.13 | 0.33 | 91.44 | 97.01 |
| 12 / 3 / 45 | 65.29 | 61.49 | 3.80 | 0.00 | 0.00 |
| 1 / 234 / 5 | 98.45 | 98.46 | −0.01 | 98.86 | 99.23 |
| 1 / 23 / 45 | 66.82 | 62.33 | 4.49 | 0.00 | 0.00 |
| 1 / 2 / 345 | 95.91 | 95.53 | 0.38 | 92.38 | 97.73 |
| 1234 / 5 | 98.56 | 98.56 | −0.01 | 99.07 | 99.28 |
| 123 / 45 | 66.86 | 62.35 | 4.50 | 0.00 | 0.00 |
| 12 / 345 | 95.91 | 95.53 | 0.38 | 92.38 | 97.73 |
| 1 / 2345 | 99.90 | 99.90 | 0.00 | 99.79 | 99.95 |
| 12345 | 100.00 | 100.00 | 0.00 | 100.00 | 100.00 |

**Table S2** SummEval across all 16 partitions

| Partition | A | B | E | H | Ambiguous (%) |
|:---|---:|---:|---:|---:|---:|
| 1 / 2 / 3 / 4 / 5 | 44.04 | 32.07 | 11.97 | 0.00 | 0.00 |
| 12 / 3 / 4 / 5 | 45.36 | 32.37 | 12.99 | 0.00 | 0.00 |
| 1 / 23 / 4 / 5 | 53.05 | 40.01 | 13.04 | 0.00 | 0.00 |
| 1 / 2 / 34 / 5 | 64.46 | 56.34 | 8.12 | 62.29 | 69.34 |
| 1 / 2 / 3 / 45 | 56.02 | 45.29 | 10.73 | 0.00 | 0.00 |
| 123 / 4 / 5 | 55.23 | 41.14 | 14.09 | 0.00 | 0.00 |
| 12 / 34 / 5 | 65.79 | 56.65 | 9.14 | 62.29 | 69.34 |
| 12 / 3 / 45 | 57.34 | 45.59 | 11.75 | 0.00 | 0.00 |
| 1 / 234 / 5 | 80.41 | 75.31 | 5.11 | 83.43 | 82.18 |
| 1 / 23 / 45 | 65.03 | 53.24 | 11.80 | 0.00 | 0.00 |
| 1 / 2 / 345 | 80.27 | 74.66 | 5.61 | 73.95 | 85.65 |
| 1234 / 5 | 82.91 | 77.75 | 5.16 | 84.40 | 83.69 |
| 123 / 45 | 67.21 | 54.36 | 12.85 | 0.00 | 0.00 |
| 12 / 345 | 81.59 | 74.96 | 6.63 | 73.95 | 85.65 |
| 1 / 2345 | 97.46 | 97.01 | 0.45 | 98.90 | 98.49 |
| 12345 | 100.00 | 100.00 | 0.00 | 100.00 | 100.00 |

# S3 Sensitivity to the decision and judge set

If the threshold is 2, 3 or 5, the rule that deletes the boundary between 3 and 4 preserves decisions exactly. Another way to examine sensitivity is to deliberately combine the two grades straddling each possible threshold. Table S3 shows the pooled empirical error when only that merged grade is supplied, alongside leave-one-source-out error when the decoder also sees the judge and dimension. The pooled minimum is an in-sample result.

**Table S3** Recovery errors when the deleted boundary coincides with the cut

| Panel | Cut | Mixed scores | Pooled (%) | With IDs (%) |
| --- | ---: | ---: | ---: | ---: |
| RINoBench | 2 | 44 | 0.05 | 0.10 |
| RINoBench | 3 | 467 | 2.22 | 2.22 |
| RINoBench | 4 | 1,881 | 21.87 | 21.87 |
| RINoBench | 5 | 1,471 | 0.72 | 0.72 |
| SummEval | 2 | 1,837 | 1.51 | 1.51 |
| SummEval | 3 | 5,391 | 12.84 | 12.54 |
| SummEval | 4 | 8,875 | 29.27 | 21.41 |
| SummEval | 5 | 7,216 | 16.31 | 12.04 |

The score-only decoder loses a decision on a minority-side judgment. The side-informed decoder learns a separate majority per judge and dimension in the other clusters. A tie breaks toward the lower decision. An unseen mixed category is treated as a tie. No decoding is needed for pure categories. Judgments that share a document never supply majority counts for one another in the same held-out fold.

Table S4 separates years and dimensions.

**Table S4** Conflict counts by source year and summary dimension

| Subset | Pairs | Conflicts | Hidden | H (%) |
| --- | ---: | ---: | ---: | ---: |
| Coherence | 4,800 | 1,164 | 1,086 | 93.30 |
| Consistency | 4,800 | 659 | 285 | 43.25 |
| Fluency | 4,800 | 2,476 | 1,001 | 40.43 |
| Relevance | 4,800 | 1,997 | 1,550 | 77.62 |
| 2022 | 2,226 | 716 | 691 | 96.51 |
| 2023 | 3,591 | 1,212 | 1,072 | 88.45 |

# S4 The archival verdict conversion

For each of the 99 selected ideas the historical pipeline supplied the same retrieved evidence to the two prompt bundles. Each output had fields for a status, a confidence and a rationale. Its status field accepted a string, and its default named the insufficient-evidence category. The argument called validator in the run identifier did not change the ultimate mapping. The release calls the strings captured before vocabulary fallback completed literals. Table S5 groups these literals by direction.

**Table S5** Diagnostic readings of completed verdict strings

| Direction | Strings | Role |
| --- | --- | --- |
| Positive | NOVEL, CANDIDATE_NOVEL, CANDIDATE_NOVELTY | First two rejected |
| Negative | NOT_NOVEL, PRIOR_ART_FOUND, EXISTING, NEAR_DUPLICATE | First two rejected |
| Relatedness | CLOSELY_RELATED, PARTIAL_OVERLAP | Both accepted |
| Abstention | INSUFFICIENT_EVIDENCE, SEARCH_COVERAGE_LIMITED | Both accepted |

Direction describes wording, not equivalence of scientific claims.

Among 198 legacy outputs, 165 unrecognized negative strings and 29 unrecognized positive strings fell back to insufficient evidence. The other four outputs included three candidate claims and one semantic abstention. On the full bundle all 198 were accepted. In the historical sample we used exact source titles as a conservative clustering choice for repeated parent records. The 99 cases yielded 95 title clusters. Table S6 lists discordant legacy pairs.

**Table S6** Legacy pairs with different completed literals

| One literal | Other literal | Pairs | Merged |
| --- | --- | ---: | ---: |
| NOT_NOVEL | PRIOR_ART_FOUND | 17 | 17 |
| CANDIDATE_NOVEL | NOVEL | 4 | 4 |
| NOT_NOVEL | NOVEL | 3 | 3 |
| NOT_NOVEL | CANDIDATE_NOVEL | 2 | 2 |
| CANDIDATE_NOVEL | INSUFFICIENT_EVIDENCE | 1 | 1 |
| CANDIDATE_NOVEL | CANDIDATE_NOVELTY | 3 | 0 |

Order within a pair is ignored. Merged counts use the historical fallback rule.

The full history contains model abstentions later overwritten with a policy marker. Counting them twice would overstate abstention. We assign final policy markers first, vocabulary fallback second and preserved semantic abstention third. Across 2,520 complete records the origins of final abstentions are mutually exclusive. No first-attempt repair-rate claim follows from these completed statuses.

# S5 Order pairs, controls and replication

**Table S7** MT-Bench winners in aligned model coordinates

| First / second | Model 1 | Model 2 | Tie | Error | Total |
| --- | ---: | ---: | ---: | ---: | ---: |
| Model 1 | 771 | 275 | 56 | 0 | 1,102 |
| Model 2 | 138 | 2,854 | 163 | 3 | 3,158 |
| Tie | 41 | 109 | 389 | 0 | 539 |
| Error | 0 | 1 | 0 | 0 | 1 |
| Total | 950 | 3,239 | 608 | 3 | 4,800 |

Table S7 shows how the MT-Bench export keeps both order judgments in canonical model coordinates. The term error in the source is a recorded error flag. It does not by itself distinguish a malformed model response from other processing failures. The table sums over original question, turn and model pairing. Each record contributes exactly once.

## S5.1 Matched synthetic inputs

The symbols 0, 1 and 2 represent abstention, low and high. Non-abstention aliases are 4 and 5. Normalization restores 1 and 2. The invalid channel maps both aliases to 3, a separate code. The fallback maps them to 0. All channels see the same alias draws. Applying identical random labels to different mechanisms would not test collision with a genuine abstention.

For each of 45 parameter settings, the script generates 5,000 replicates with 500 pairs per replicate. Monte Carlo uncertainty for the contrast is the standard deviation of the within-replicate differences divided by the square root of 5,000. Replicates are independent within a setting. The common random numbers across alias rates make the settings dependent. All 180 channel summaries are in controls.csv.

## S5.2 Reproducibility

Online Resource 2 contains the scripts and derived counts. Run audit.py, controls.py and plot.py in that order. The first two need only Python and NumPy. The plots also require Matplotlib. The primary scripts use seed 20261222. The frozen statistics include cluster-level unordered pair counts and per-judge margins by dimension. They do not include research-idea text, source news articles, prompts, access credentials or unrestricted explanations.

# S6 Source and version log

## Research novelty

Schopf and Färber (2026), RINoBench. Repository https://github.com/TimSchopf/RINoBench at commit d94cd7b3ae8b336cd97e6ae274b3120268dbea82. We used data/final_benchmark_dataset/test.json, the seven files in data/novelty_predictions and their counterparts in data/evaluations. Table S8 reports checks against released metrics. The model order matches frequencies.csv. MAE denotes mean absolute error. Macro-F1 averages the five class-specific F1 scores.

**Table S8** Prediction alignment checks against the RINoBench release

| Model | MAE | Macro-F1 |
|---|---:|---:|
| DeepSeek-R1 | 0.99278 | 0.12343 |
| Llama-3.1-8B-Instruct | 1.00361 | 0.14587 |
| Llama-3.3-70B-Instruct | 1.04332 | 0.09452 |
| Llama-4-Scout-17B-16E-Instruct | 1.01444 | 0.12989 |
| gpt-5-2025-08-07 | 0.92780 | 0.17243 |
| gpt-oss-120b | 0.96390 | 0.14759 |
| o3-2025-04-16 | 0.93141 | 0.16165 |

## Summary assessment

Fabbri et al. (2021) supplied the underlying SummEval resource. The model judgments are from Raees (2026), version 1.0.0, https://doi.org/10.5281/zenodo.21399124. We used the four e1_summeval files in results/raw at commit 54696ab40199770ca386b9b311a8a227e6c6e0b1 of https://github.com/rahiqraees/llm-judge-reliability. File order is Gemma, Llama, Qwen and Sonnet. Dimensions are coherence, consistency, fluency and relevance.

## Order judgments

The LMSYS public MT-Bench resource is hosted at https://huggingface.co/spaces/lmsys/mt-bench. The source path is data/mt_bench/model_judgment/gpt-4_pair.jsonl. File hashes for the analyses are in inputs.json. The transformations considered in this paper are defined by our analysis and do not replace upstream benchmark results.

## Archive scope

For the research-idea pipeline the data package supplies de-identified paired strings, recorded endpoints, title-cluster indices and aggregate historical transitions. The unresolved provenance of provisional labels precludes treating them as independent human validation. Replay from the supplied data begins after model generation. See the main article for all bibliographic references.

# S7 Documenting a shorter rating scale

## S7.1 A traceable example

Table S9 reproduces the coherence scores for item summeval_000_01 from the four SummEval evaluation files described in Section S6 (Raees, 2026). The text is a news summary. Each row refers to one model judgment on that same summary. The two releases are hypothetical views of those scores. The source resource keeps the individual grades.

**Table S9** Two four-category views of one summary’s coherence ratings

| Judge | Grade | At least 4? | View A | View B |
| --- | ---: | ---: | ---: | ---: |
| Gemma | 4 | Yes | C | D |
| Llama | 3 | No | C | C |
| Qwen | 3 | No | C | C |
| Sonnet | 3 | No | C | C |

From lowest to highest, categories A, B, C and D denote 1 / 2 / 34 / 5 in view A and 1 / 2 / 3 / 45 in view B. Source grades are from Raees (2026).

The decision is whether the original rating is at least 4. View A gives all four judges the same category. No deterministic rule that reads only that category can return the four original decisions. View B makes the test equivalent to membership in category D. Only Gemma meets the threshold. The mapping would need to change for a user seeking only ratings of 5.

## S7.2 What to record with a derived release

### Identity and scope

Retain a stable source identifier, an item identifier, the judge and the rating dimension. Identify the version of the underlying judgments. In this example source document 000 has 16 summaries, and the item identifier selects summary 01. Coherence, consistency, fluency and relevance are separate observations.

### Mapping and interpretation

State which original grades each output code denotes. For view B, the decision at 4 is recoverable and the decision at 5 is not. Provide the mapping version with every derived file. When the original grades can be shared, retain them in a separate column so later users can change the decision.

### Verification

To verify the example, match the item identifier in the four files in Section S6 and read the coherence field inside scores. In Online Resource 2, filter heldout.csv to the SummEval panel and cut 4 for the full comparison. The worked example illustrates the rule. The reported estimates use all 800 summaries.